\documentclass[letterpaper]{article} % DO NOT CHANGE THIS
\usepackage{aaai2027}  % DO NOT CHANGE THIS
\usepackage[hyphens]{url}  % DO NOT CHANGE THIS
\usepackage{graphicx} % DO NOT CHANGE THIS
\usepackage{natbib}  % DO NOT CHANGE THIS AND DO NOT ADD ANY OPTIONS TO IT
\usepackage{caption} % DO NOT CHANGE THIS AND DO NOT ADD ANY OPTIONS TO IT
\usepackage{algorithm}
\usepackage{algpseudocode}

\usepackage{newfloat}
\usepackage{listings}
\DeclareCaptionStyle{ruled}{labelfont=normalfont,labelsep=colon,strut=off} % DO NOT CHANGE THIS
\floatstyle{ruled}
\newfloat{listing}{tb}{lst}{}
\floatname{listing}{Listing}

\usepackage{booktabs}
\usepackage{pifont, multirow, colortbl, amsmath}

\title{EvoMAN: An Evolution-Driven Memory-Augmented Network for \\ Infrared and Visible Video Fusion}
\author{
    Enlong Wang\textsuperscript{\rm 1},
    Jiawei Li\textsuperscript{\rm 1},
    Yunpeng Hua\textsuperscript{\rm 1},
    Hongwei Yu\textsuperscript{\rm 1},
    Yudong Zhang\textsuperscript{\rm 2},\\
    Yuchen Ding\textsuperscript{\rm 3},
    Xiaowen Zhang\textsuperscript{\rm 1},
    Wei Wang\textsuperscript{\rm 1},
    Jiansheng Chen\textsuperscript{\rm 1}
    \thanks{Corresponding author: Jiansheng Chen (jschen@ustb.edu.cn).}
}
\affiliations{
    \textsuperscript{\rm 1}University of Science and Technology Beijing, Beijing, China \\
    \textsuperscript{\rm 2}Ant Group, Beijing, China \quad
    \textsuperscript{\rm 3}BaiDu, Beijing, China \\
    \{feifeiyu935, ljw19970218\}@163.com, huayunpeng2011@126.com, yuhongwei22@xs.ustb.edu.cn, btzhangyudong@gmail.com, dyc@pku.edu.cn \{zhangxw, b2618707, jschen\}@ustb.edu.cn\\
}

\begin{document}

\maketitle

\begin{abstract}
Infrared and visible video fusion is a crucial technique for perceptual systems in dynamic scenes, aiming to generate video streams by integrating thermal cues with fine details. Existing methods commonly conduct temporal modeling within short windows, thereby providing only a narrow view of scene evolution. Consequently, the fused results fail to leverage long-range motion context. This limitation may lead to temporal inconsistency when moving objects undergo transient occlusion or interference. To resolve this limitation, we propose an evolution-driven memory-augmented network, termed EvoMAN. Our key insight is to formulate temporal cues as a reusable evolution prior and propagate historical prior knowledge beyond adjacent frames. Specifically, we first extract modality-specific temporal cues from infrared and visible sequences and integrate them into a joint evolution prior that characterizes scene dynamics. Then, a memory bank stores and retrieves informative prior items, enabling the network to access non-adjacent motion context. Finally, the retrieved information is incorporated into spatial-temporal aggregation to modulate current spatial features, emphasizing dynamic targets while maintaining a stable background. Extensive experiments on multiple benchmarks demonstrate that EvoMAN produces fused videos with superior spatial quality and temporal coherence compared with state-of-the-art methods.
\end{abstract}

% Uncomment the following to link to your code, datasets, an extended version or similar.
% You must keep this block between (not within) the abstract and the main body of the paper.
\begin{links}
    \link{Code}{https://github.com/EnLong-wang/EvoMAN}
\end{links}

\section{Introduction}
\begin{figure}[h]
\centering
\includegraphics[width=\linewidth]{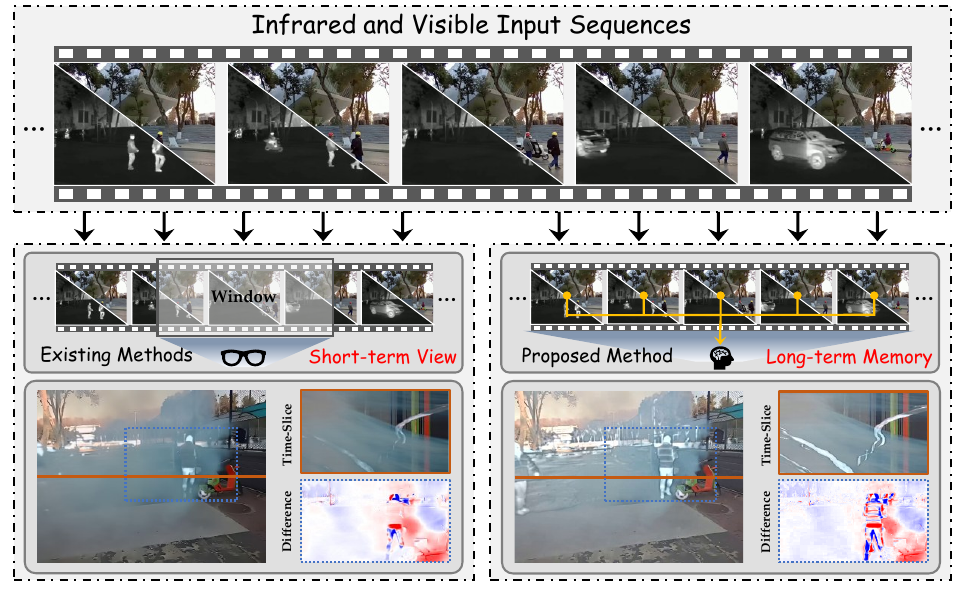} 
\caption{Distinction between existing methods and the proposed EvoMAN. Our memory mechanism breaks through window restriction, maintaining outstanding performance even when the scene changes drastically.}
\label{fig_intro}
\end{figure}

A single-modality sensor typically provides an incomplete description of complex scenes \cite{cheng2026evanet, li2025mulfs}. For instance, visible sensors can capture rich details and spectral information, but their imaging quality degrades under low-illumination and occlusion. Although infrared sensors perceive thermal radiation and remain available under poor visibility, they suffer from poor texture exhibition \cite{li2023learning}. By leveraging their complementary properties, infrared and visible fusion has become an effective technology for comprehensive scene representation, with broad applications in security surveillance \cite{wang2026cfi} and autonomous driving \cite{liu2025dcevo}. In practical visual perception systems, data are commonly acquired as continuous video streams rather than isolated frames. This encourages researchers to perform video fusion beyond image-level integration and focus on correlation across consecutive frames.

To exploit temporal cues in videos, mainstream fusion methods adopt a sliding-window strategy, where multi-frame clips are processed sequentially  \cite{guo2022mlf}. In practice, motion patterns frequently span a long time range. The historical status of dynamic objects may be kept in distant frames, providing valuable context for current fusion \cite{cheng2022xmem}. \ding{182} However, existing works only perform temporal modeling within each short window, ignoring long-range dependencies. This restricted temporal scope weakens the characterization of motion continuity, making the results prone to frame fluctuation and background flickering.

The cross-frame variations in dynamic regions illustrate the evolution process of the video content \cite{pang2026EBRNet}. Most approaches have attempted to introduce optical-flow warping or temporal attention mechanisms to model temporal evolution, while these operations can be viewed as inter-frame alignment or weight allocation \cite{liu2026sdmfusion}. \ding{183} The temporal information is not organized into an explicit fusion-oriented prior, making it difficult to support subsequent spatial-temporal aggregation. Frequently, the outputs present blurred motion boundaries, which further reduce the reliability for the downstream tracking task.

For video data, cross-modality complementarity embodies not only spatial appearance but also evolution patterns of a scene. Infrared videos mainly capture the motion trajectories of thermal targets, whereas visible videos reveal luminance dynamics and edge displacements. These modality-specific temporal cues require tailored extraction schemes to offer reliable guidance for fusion. \ding{184} However, prevailing methods usually extract the temporal cues from two videos in a modality-agnostic manner \cite{zhao2025univf}. Such an identical treatment will encode heterogeneous cues into a unified feature domain, further causing temporal attenuation and cross-modality interference.

Motivated by the above observations, we propose EvoMAN, a memory-augmented network with scene evolution priors for infrared and visible video fusion. Rather than limiting temporal modeling to the current short window, EvoMAN establishes a persistent memory bank that records informative historical states and accesses non-adjacent motion context during fusion. Concretely, we first extract modality-specific temporal cues according to the distinct characteristics of infrared and visible videos. These complementary cues are integrated into a joint evolution prior, which explicitly guides subsequent spatial-temporal aggregation. Based on this prior, EvoMAN constructs a bounded memory bank, where each memory item stores a key-value embedding of the previous prior. This design enables the current frame to query relevant items and retrieve long-range dependencies beyond the local window. Moreover, we further introduce region-aware temporal supervision to stabilize static areas while preserving valid motion. Overall, EvoMAN possesses prominent temporal awareness, leading to sharper moving objects and more coherent background responses. As shown in Fig. 1, comparison results show that the proposed method preserves salient persons and ensures temporal stability in challenging scenarios. Our main contributions can be summarized as follows:
\begin{itemize}
\item We propose EvoMAN, a novel memory-augmented framework for video fusion, enabling the fusion process to query non-adjacent historical states and produce temporally consistent video results.
\item We formulate the temporal cues into a joint evolution prior to explicitly guide spatial-temporal aggregation, maintaining stability in static regions while preserving meaningful motion.
\item We design a modality-aware temporal extraction strategy that captures modality temporal cues according to the distinct properties of input videos, ensuring a more precise expression of scene variation.
\item Extensive experiments conducted across multiple benchmarks validate that our EvoMAN can produce coherent fused videos and achieve high accuracy in downstream tracking task.
\end{itemize}

\section{Related Works}
Prevailing works have introduced various architectures to perform image-level fusion \cite{li2025a2rnet, wang2024sdfuse}, including CNN \cite{li2026unifusion}, GAN \cite{gao2023dcdr}, Transformers \cite{ma2022swinfusion}, and diffusion models \cite{zhang2024text}. As a representation, MLFuse \cite{lei2025mlfuse} integrated spatial-spectral domain optimization and edge-guided learning to decouple the fusion process. To retain intermediate feature, MHW-GAN \cite{zhao2024mhwgan} designed a hierarchical wavelet generator and multiple discriminators, thereby enhancing structure in results. Transformer-based SigFusion \cite{wang2026sigfusion} establishes a signal representation space to facilitate hierarchical feature learning. Mask-DiFuser \cite{tang2026maskdifuser} employed a diffusion-based fusion framework that iteratively denoises Gaussian noise under complementary content guidance. Moreover, multi-task learning paradigms are proposed to improve the practicality of fusion algorithms \cite{wu2025sage, liu2026symbiotic, xu2025urfusion}. Although image fusion methods have achieved promising performance, directly applying them to video sequences fails to leverage temporal dependencies across consecutive frames, leading to flickering artifacts \cite{wang2025lartap, li2023gesenet}.

\begin{figure*}[h]
\centering
\includegraphics[width=\textwidth]{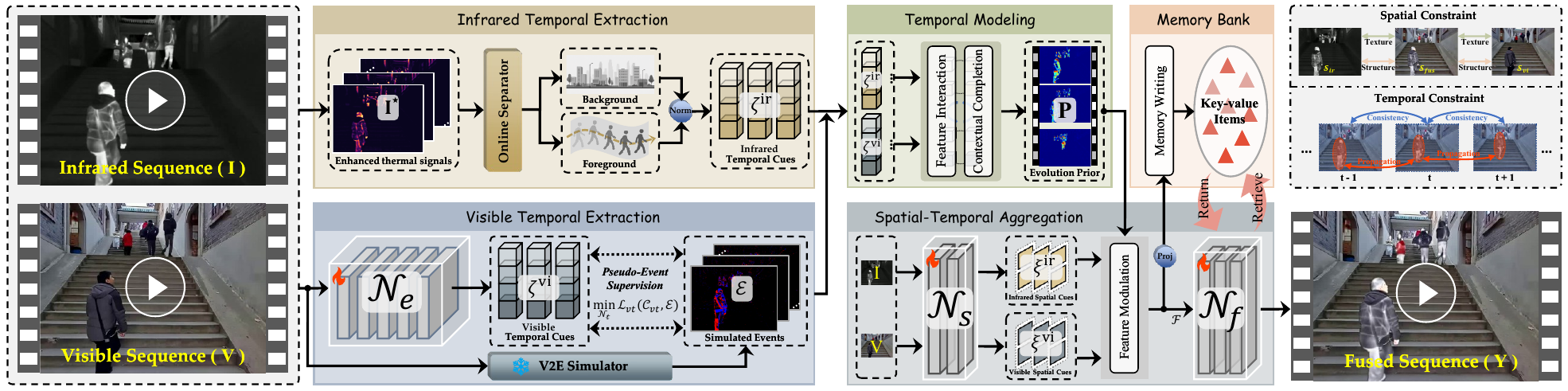} 
\caption{Overall pipeline of the proposed EvoMAN. The modality-specific temporal cues are integrated into a joint evolution prior, which is further stored in the memory bank to achieve long-range temporal modeling.}
\label{fig_pipe}
\end{figure*}

Recently, video fusion technologies have attracted increasing attention. RCVS \cite{xie2024rcvs} developed a registration-fusion framework to implement cross-modality interaction with spatial-temporal calibration. CMVF \cite{ding2026cmvf} proposed a deformation estimation network to compensate for spatial misalignment during the fusion process. Beyond geometric alignment, TemCoCo \cite{gong2025temcoco} incorporated visual-semantic collaboration into video fusion and explicitly models temporal dependencies and consistency constraints. To handle time-varying illumination, Seq-IF \cite{han2026seqif} decoupled static and dynamic components of videos and adjusted illumination consistency across consecutive frames. UniVF \cite{zhao2025univf} provided a novel fusion solution that aggregates adjacent-frame information through multi-frame learning and optical flow-based feature warping. Unfortunately, its dense flow prediction inevitably increases computational cost. To address this efficiency issue, SDMFusion \cite{liu2026sdmfusion} proposed a streaming diffusion network that replaces iterative denoising with one-step sampling while using feature-propagated temporal aggregation to improve both fusion fidelity and temporal stability. However, its temporal propagation mainly operates on generic visual features, making it difficult to distinguish target-related evolution from spurious variations caused by background fluctuation \cite{guo2024dftp}. Moreover, compressing historical information into a hidden state tends to bias the model towards recent frames, limiting its ability to reuse earlier but highly relevant motion experience \cite{yang2024motion}. By comparison, our method stores historical states with explicit prior-indexed key-value embeddings, enabling non-adjacent context retrieval.

\section{Methodology}
\subsection{Overview}
Given an infrared and visible sequence pair $\{\mathbf{I}_t, \mathbf{V}_t\}_{t=1}^T$ spanning $T$ frames, we aim to generate an outstanding fused sequence $\{\mathbf{Y}_{t}\}_{t=1}^T$. As illustrated in Fig. 2, the proposed network first performs modality-specific temporal extraction on $\mathbf{I}_t$ and $\mathbf{V}_t$ to obtain their specific temporal cues. For the infrared modality, we derive the motion of thermal targets based on an online separator. Simultaneously, a pseudo-event signal $\mathcal{E}$ is introduced to capture edge dynamics in visible modality \cite{jiang2024evrgbhand, li2024eventass}. Afterwards, we integrate the obtained cues $(\zeta^{\mathrm{ir}}_{t}, \zeta^{\mathrm{vi}}_{t})$ into a joint evolution prior $\mathbf{P}_{t}$, characterizing the comprehensive evolution process of scenes. $\mathbf{P}_{t}$ is then used to modulate spatial features, enabling the network to adaptively focus on crucial motion regions \cite{zhao2025free, zhang2024tmp}. Notably, we further employ $\mathbf{P}_{t}$ to achieve region-aware temporal supervision, promoting stability in static regions while preserving realistic motion. To extend temporal modeling beyond the current window, the compressed prior is stored in a memory bank and provides long-range context during subsequent fusion. Ultimately, the fusion subnet $\mathcal{N}_f$ is able to utilize meaningful information from non-adjacent frames through a memory retrieval mechanism, promoting the continuity of the fused videos.

\begin{figure}[h]
\centering
\includegraphics[width=\linewidth]{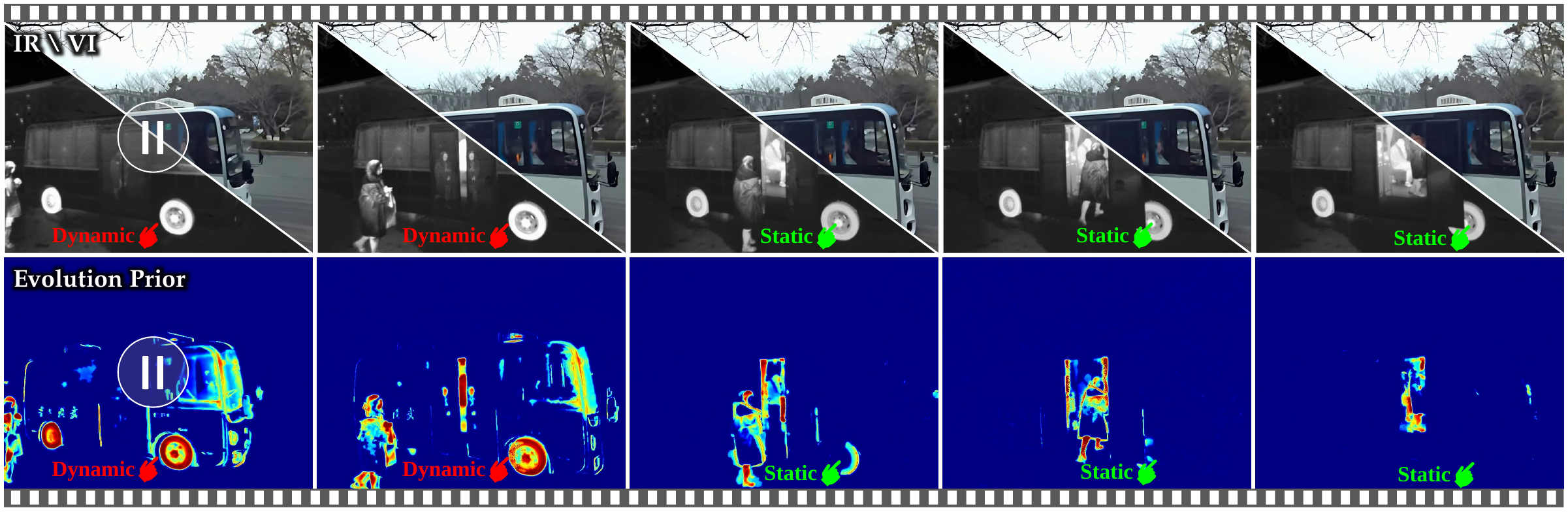} 
\caption{Visualization of evolution prior $\mathbf{P}_t$. It can be easily observed that $\mathbf{P}_t$ represents the motion information of the scene rather than visually salient regions.}
\label{fig_vis}
\end{figure}

\subsection{Modality Temporal Extraction}
In this section, we elaborate on how to extract temporal cues that serve as the basis of long-term memory propagation. Given the infrared sequence $\mathbf{I}_t$ , we first enhance thermal signals to obtain $\mathbf{I}^{\star}_t$, which is employed to maintain a background representation $\mathcal{B}_t$ \cite{huang20252t2ta}. Since background responses tend to recur over time, $\mathcal{B}_t$ can be estimated by locating the densest nearest neighbor cluster over a temporal length $H$ for each pixel $x$:
\begin{equation}
\mathcal{B}_t(x) = \arg\max_{v \in \mathcal{H}_{t}(x)} \frac{1}{d_K(v, \mathcal{H}_{t}(x)) + \epsilon_1},
\end{equation}
where $\mathcal{H}_{t}(x)={\mathbf{I}_{t-\tau}^{\star}(x)}_{\tau=1}^{H}$ and $d_K(\cdot)$ denotes the distance to the K-nearest historical observation. $\epsilon_1$ is a small constant for numerical stability. The infrared temporal cues $\zeta^{\mathrm{ir}}_{t}$ are formulated as the positive discrepancy between the current $\mathbf{I}^{\star}_t$ and estimated $\mathcal{B}_t$:
\begin{equation}
\zeta^{\mathrm{ir}}_{t} = \text{Norm} \left( (\mathbf{I}^{\star}_{t} - \mathcal{B}_t)_+ \right),
\end{equation}
where $(\cdot)_+$ retains positive responses and $\text{Norm}(\cdot)$ represents frame-wise normalization.

In parallel, to extract temporal cues $\zeta^{\mathrm{vi}}_{t}$ of the visible sequence $\mathbf{V}_t$, we introduce pseudo-event supervision through a V2E simulator \cite{hu2021v2e} to guide the network to capture high-frequency edge variations. Event signals naturally respond to dynamic intensity changes and moving boundaries, while filtering out static appearance redundancy \cite{duan2025eventaid}. We construct a two-channel tensor $\mathbf{V}^{\star}_t$:
\begin{equation}
    \mathbf{V}^{\star}_t = \text{Concat}\left(|\Delta \mathbf{V}_t|, \mathbf{G}_t\right),
\end{equation}
where $\Delta\mathbf{V}_t = \mathbf{V}_t-\mathbf{V}_{t-1}$ and $\mathbf{G}_t$ is the gradient magnitude map from $\mathbf{V}_t$. $\text{Concat}(\cdot)$ denotes channel-wise concatenation. We then send $\mathbf{V}^{\star}_t$ to subnet $\mathcal{N}_{e}$ and append a warm-up stage before formal training to optimize $\mathcal{N}_{e}(\cdot)$ separately with loss $\mathcal{L}_e$, which is constructed by pseudo-event signals. After this, event data are not required during inference; the visible temporal cues $\zeta^{\mathrm{vi}}_{t}$ can be directly derived from $\mathcal{N}_e$.

To achieve the multi-modality temporal modeling, $\zeta^{\mathrm{ir}}_{t}$ and $\zeta^{\mathrm{vi}}_{t}$ are integrated into a joint evolution prior. We perform a cross-modality synergistic interaction:
\begin{equation}
    \mathbf{P}^{'}_t = \Phi(\text{Concat}(\zeta^{\mathrm{ir}}_{t}, \zeta^{\mathrm{vi}}_{t}, \zeta^{\mathrm{ir}}_{t} \odot \zeta^{\mathrm{vi}}_{t},|\zeta^{\mathrm{ir}}_{t}-\zeta^{\mathrm{vi}}_{t}|)),
\end{equation}
where $\Phi$ denotes a convolutional interaction layer with nonlinear activation. $\odot$ signifies element-wise multiplication. The prior $\mathbf{P}_t$ is obtained through a contextual completion operation:
\begin{equation}
    \mathbf{P}_t = \mathbf{P}^{'}_t + \text{AvgPool}(\mathbf{P}^{'}_t),
\end{equation}
where the $\text{AvgPool}(\cdot)$ propagates reliable local activation to neighboring regions, improving spatial continuity. As shown in Fig. 3, the $\mathbf{P}_t$ highlights motion patterns and will be used for the subsequent long-term memory propagation.

\subsection{Evolution Memory Storage}
To capture long-range temporal dependencies beyond a local window, we design an evolution memory bank $\mathcal{M}$, which maintains a persistent key-value bank that registers historical evolution states with rich information. It can be conceptualized as a set of triplets:
\begin{equation}
    \mathcal{M} = \left\{ \left( \mathbf{k}_j, \mathbf{v}_j, \mathbf{u}_j \right) \right\}_{j=1}^{N}, N\leq\Omega 
\end{equation}
where $\mathbf{k}_j$ is a compact descriptor of the evolution prior $\mathbf{P}$, $\mathbf{v}_j$ represents the corresponding $\mathbf{P}$-related spatial embedding, and $\mathbf{u}_j$ records utility score of $\mathbf{v}_j$. Since the memory is maintained independently for each sequence and bounded by a fixed capacity $\Omega$, its storage cost does not increase with the video length. To be specific, we define the $\mathbf{k}$ stored in $\mathcal{M}$ at time $t$ as:
\begin{equation}
    \mathbf{k}_t = \frac{\Psi\left(\mathbf{P}_t\right)}{\|\Psi\left(\mathbf{P}_t\right)\|_2 + \epsilon_2},
\label{kj}
\end{equation}
where $\Psi(\cdot)$ contains pooling and vector flattening. The $\mathbf{v}_t$ embodies reusable spatial cues associated with the current $\mathbf{P}_t$ and it can be computed by:
\begin{align}
    & \mathcal{F}_t^{\mathrm{mod}} = \text{Mod}(\xi^{\mathrm{ir}}_t, \xi^{\mathrm{vi}}_t,\mathbf{P}_t), \\
    & \mathbf{v}_t = \Gamma(\mathcal{F}_t^{\mathrm{mod}}),
\end{align}
where $\xi^{\mathrm{ir}}_t$ and $\xi^{\mathrm{vi}}_t$ signify the spatial cues from input $\mathbf{I}_t$ and $\mathbf{V}_t$. $\text{Mod}$ and $\mathcal{F}_t^{\mathrm{mod}}$ represent feature modulation operation and resulting modulated features, respectively. $\Gamma$ projects these intermediate features into memory embedding.

When $\mathbf{v}_t$ is written into the $\mathcal{M}$ as a new item, its corresponding $\mathbf{u}$ is initialized to 1. After memory writing, $\mathcal{M}$ at time $t$ is updated as:
\begin{equation}
    \mathcal{M}_{t} = \Pi\left( \mathcal{M}_{t-1} \cup \left\{ \left(\mathbf{k}_t, \mathbf{v}_t, 1 \right) \right\} \right),
\end{equation}
where $\Pi(\cdot)$ defines a bounded truncation function that keeps the cardinality of the memory bank below the fixed capacity $\Omega$. Whenever the threshold is violated, an eviction routine is triggered to discard the items with the lowest utility scores. This bounding mechanism ensures that the storage footprint remains invariant to the overall length of the video, while retaining the most informative memory items over time.

\begin{algorithm}[t]
\caption{Training process of EvoMAN}
\label{alg:training_process}
\begin{algorithmic}[1]
\Require Source videos $(\mathbf{I},\mathbf{V})$, pseudo-labels
$\mathcal{E}$, training epochs $(N_1,N_2)$, network parameters
$(\omega_1,\omega_2)$
\Ensure Updated network parameters $(\omega_1,\omega_2)$

\Statex \textit{\% Stage I: Warm-up}
\For{epoch from $1$ to $N_1$}
    \State \ding{172}: $\zeta^{\mathrm{vi}} \leftarrow \mathcal{N}_{e}(\mathbf{V};\omega_1)$
    \State \ding{173}: $\mathcal{L}_{e} \leftarrow \mathcal{L}_{e}(\zeta^{\mathrm{vi}}, \mathcal{E})$
    \State \ding{174}: $\omega_1 \leftarrow \operatorname{Update} (\omega_1,\nabla_{\omega_1}\mathcal{L}_{e})$
\EndFor

\Statex \textit{\% Stage II: Formal fusion}
\For{epoch from $1$ to $N_2$}
    \For{each paired $(\mathbf{I},\mathbf{V})$}
        \State Initialize the memory bank: $\mathcal{M}$
        
        \For{each sequences $(\mathbf{I}_t,\mathbf{V}_t)$}
            \State \ding{172}: $\mathbf{P}_t \leftarrow \Phi(\mathbf{I}_t,\mathbf{V}_t)$
            \State \ding{173}: $\mathbf{m}_t \leftarrow \operatorname{Read}(\mathcal{M},\mathbf{P}_t)$
            \State \ding{174}: $\mathbf{Y}_t \leftarrow \mathcal{N}_{f} (\mathbf{I}_t,\mathbf{V}_t,\mathbf{P}_t,\mathbf{m}_t)$
            \State \ding{175}: $\mathcal{M} \leftarrow \operatorname{Write} (\mathcal{M},\mathbf{P}_t)$
            \State \ding{176}:
            $\mathcal{L}_{fus} \leftarrow \mathcal{L}_{fus}(\mathbf{Y}_t, \mathbf{I}_t, \mathbf{V}_t)$
            \State \ding{177}:
            $\omega_2 \leftarrow \operatorname{Update}(\omega_2, \nabla_{\omega_2}\mathcal{L}_{fus})$
        \EndFor
    \EndFor
\EndFor
\end{algorithmic}
\end{algorithm}

\begin{figure*}[h]
\centering
\includegraphics[width=\textwidth]{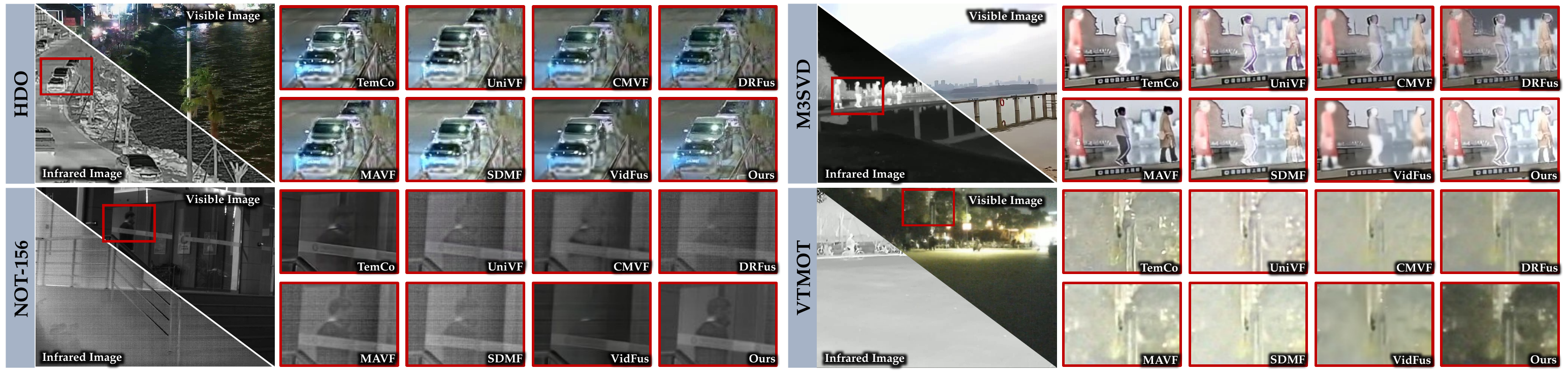} 
\caption{Qualitative comparison of spatial fusion quality between our EvoMAN and state-of-the-art approaches on four datasets.}
\label{fig_fus}
\end{figure*}

\begin{table*}[!t]
\centering
\footnotesize
\renewcommand{\arraystretch}{1.0}
\caption{Quantitative comparison of spatial fusion quality with state-of-the-art approaches on four datasets. \textbf{Bold} highlights the best values, while \underline{underline} indicates the second-best results.}
\setlength{\tabcolsep}{1.8mm}{
\begin{tabular}{c|c|ccc|ccc|ccc|ccc}
    \toprule[0.8pt]
    \multirow{2}{*}{\textbf{Method}} & \multirow{2}{*}{\textbf{Pub.}} & \multicolumn{3}{c|}{\textbf{HDO}} & \multicolumn{3}{c|}{\textbf{M3SVD}} & \multicolumn{3}{c|}{\textbf{NOT-156}} & \multicolumn{3}{c}{\textbf{VTMOT}} \\ 
        & & NMI$_{\uparrow}$ & VIF$_{\uparrow}$ & SSIM$_{\uparrow}$
        & NMI$_{\uparrow}$ & VIF$_{\uparrow}$ & SSIM$_{\uparrow}$
        & NMI$_{\uparrow}$ & VIF$_{\uparrow}$ & SSIM$_{\uparrow}$
        & NMI$_{\uparrow}$ & VIF$_{\uparrow}$ & SSIM$_{\uparrow}$ \\
    \midrule
    TemCoCo & \textit{ICCV'25} & 0.394 & 0.588 & 0.606 & 0.599 & 0.715 & 0.605 & 0.389 & 0.590 & 0.641 & 0.487 & 0.704 & 0.666 \\
    UniVF & \textit{NeurIPS'25} & \underline{0.513} & \textbf{0.801} & 0.652 & 0.727 & 0.937 & 0.634 & \textbf{0.532} & 0.949 & 0.692 & \underline{0.627} & 0.960 & 0.685 \\
    CMVF & \textit{Inf. Fus.'26} & 0.445 & 0.758 & 0.656 & 0.705 & 0.946 & \underline{0.640} & 0.480 & 0.847 & 0.705 & 0.510 & 0.827 & \underline{0.709} \\
    DRFusion & \textit{ICML'26} & 0.433 & 0.665 & \underline{0.662} & 0.459 & 0.609 & 0.631 & 0.447 & 0.817 & 0.701 & 0.462 & 0.747 & \textbf{0.717}\\ 
    MAVFusion & \textit{ECCV'26} & 0.435 & 0.758 & 0.634 & 0.752 & \underline{1.084} & 0.634 & 0.421 & 0.818 & 0.654 & 0.534 & 0.944 & 0.681 \\
    SDMFusion & \textit{CVPR'26} & 0.384 & 0.763 & 0.632 & 0.537 & 0.950 & 0.586 & 0.383 & \underline{0.956} & 0.664 & 0.447 & \textbf{0.968} & 0.669 \\
    VideoFusion & \textit{CVPR'26} & 0.457 & 0.594 & 0.634 & 0.617 & 0.701 & 0.633 & 0.431 & 0.523 & 0.613 & 0.519 & 0.669 & 0.680 \\
    
    \rowcolor{black!10} Ours & - & \textbf{0.540} & \underline{0.783} & \textbf{0.667} & \textbf{0.926} & \textbf{1.087} & \textbf{0.646} & \underline{0.518} & \textbf{0.958} & \textbf{0.709} & \textbf{0.656} & \underline{0.963} & 0.687 \\ 
    \bottomrule[0.8pt]
    \end{tabular} }
\label{tab:table1}
\end{table*}

\subsection{Spatial-Temporal Aggregation}
Based on the previously established memory bank $\mathcal{M}$, we further perform spatial-temporal aggregation to incorporate historical evolution knowledge into the fusion process. A query $\mathbf{q}_t$ is generated from the current evolution prior using the same projection and normalization as in Eq.~(7). Its affinity with the $j$-th memory key $\mathbf{k}_j$ is computed as
\begin{equation}
    \mathbf{a}_{t,j} = {\mathbf{q}_t}^T \mathbf{k}_j.
\end{equation}
We then retrieve the relevant historical items from $\mathcal{M}$ and denote their index set by $\theta$. These items will be converged through a weighting function:
\begin{equation}
    \mathbf{m}_t = \sum_{j \in \theta} \alpha_{t,j} \mathbf{v}_j,
\end{equation}
where $\mathbf{m}_t$ represents the retrieved long-term evolution embedding, which contains reusable historical spatial cues associated with current moment. $\alpha_{t,j}$ is the weight value derived from $\mathbf{a}_{t,j}$. Meanwhile, the utility scores $\mathbf{u}$ of the selected items increase the utility scores $\mathbf{u}$ due to their contributions.

During current-frame fusion, let $\mathcal{F}_t^{\mathrm{mod}}$ denote features modulated by the evolution prior. Within $\mathcal{N}_f$, the retrieved memory embedding $\mathbf{m}_t$ is selectively incorporated through a gated interaction to inject historical context:
\begin{equation}
    \mathbf{A}_t = \text{Sigmoid}(\mathcal{F}_t^{\mathrm{mod}} \odot \mathbf{m}_t),
\end{equation}
where $\mathbf{A}_t$ is a spatial compatibility gate. The memory-augmented features are then obtained as:
\begin{equation}
    \mathcal{F}_t = \mathcal{F}_t^{\mathrm{mod}} + \Lambda(\mathbf{A}_t \odot \mathbf{m}_t),
\end{equation}
where $\Lambda$ denotes a stacked convolution block. This gated aggregation prevents historical information from being blindly injected into the current frame. Instead, only memory items compatible with the current prior-modulated feature are selected. Finally, the fused frame is reconstructed by:
\begin{equation}
    \mathbf{Y}_t = \mathcal{D}(\mathcal{F}_t),
\end{equation}
where $\mathcal{D}(\cdot)$ is the reconstruction decoder. The fused frames $\{\mathbf{Y}_t\}_{t=1}^T$ are sequentially assembled along the temporal axis to form the output video. Each fused frame encodes current-frame motion information and historically retrieved prior knowledge, thereby exploiting long-range temporal context.

\begin{figure}[h]
\centering
\includegraphics[width=\linewidth]{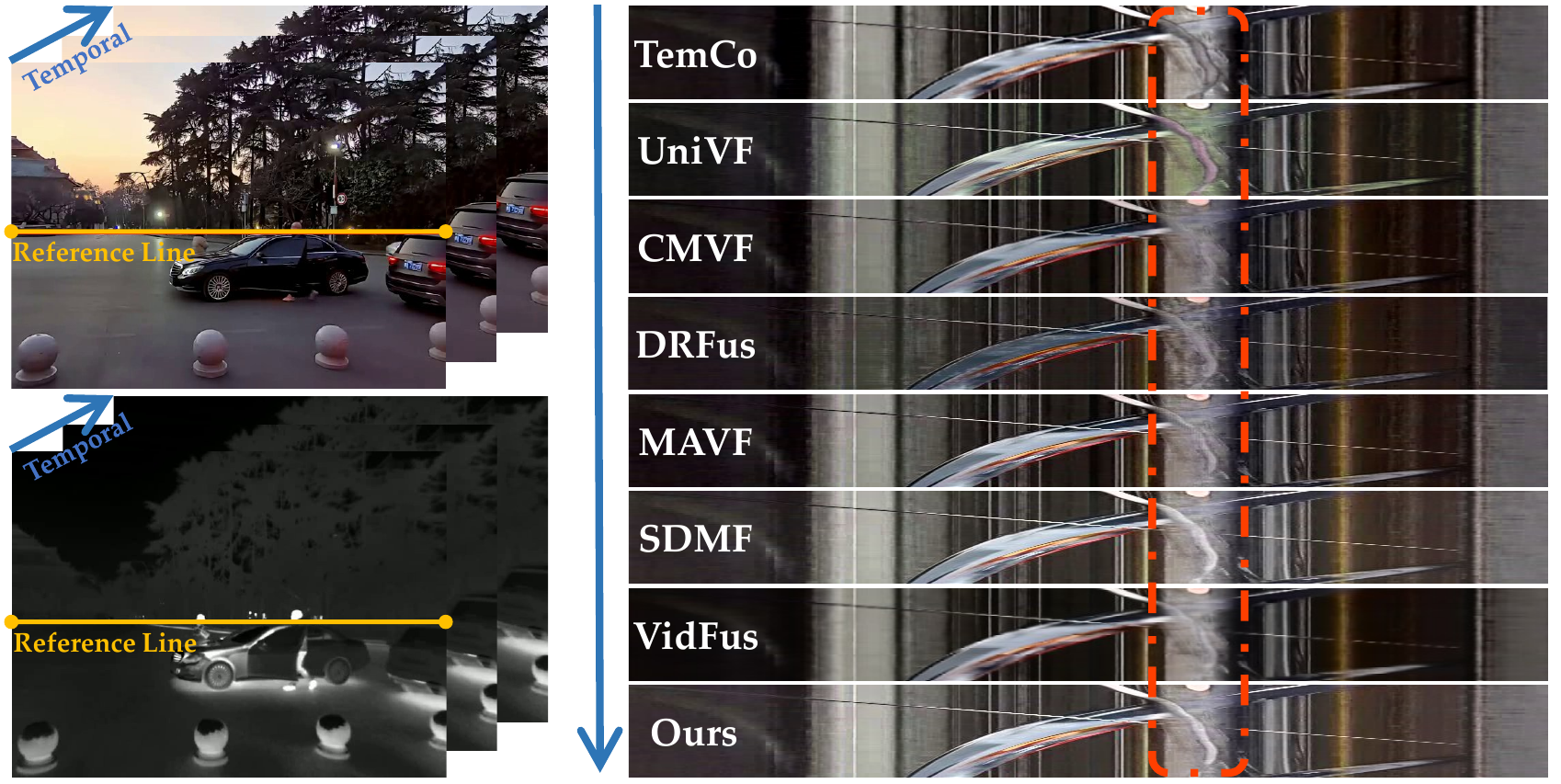} 
\caption{Presentation of the time-slice map based on the reference line. Our method reveals clear trajectories of pixels.}
\label{fig_tem1}
\end{figure}

\begin{figure}[h]
\centering
\includegraphics[width=\linewidth]{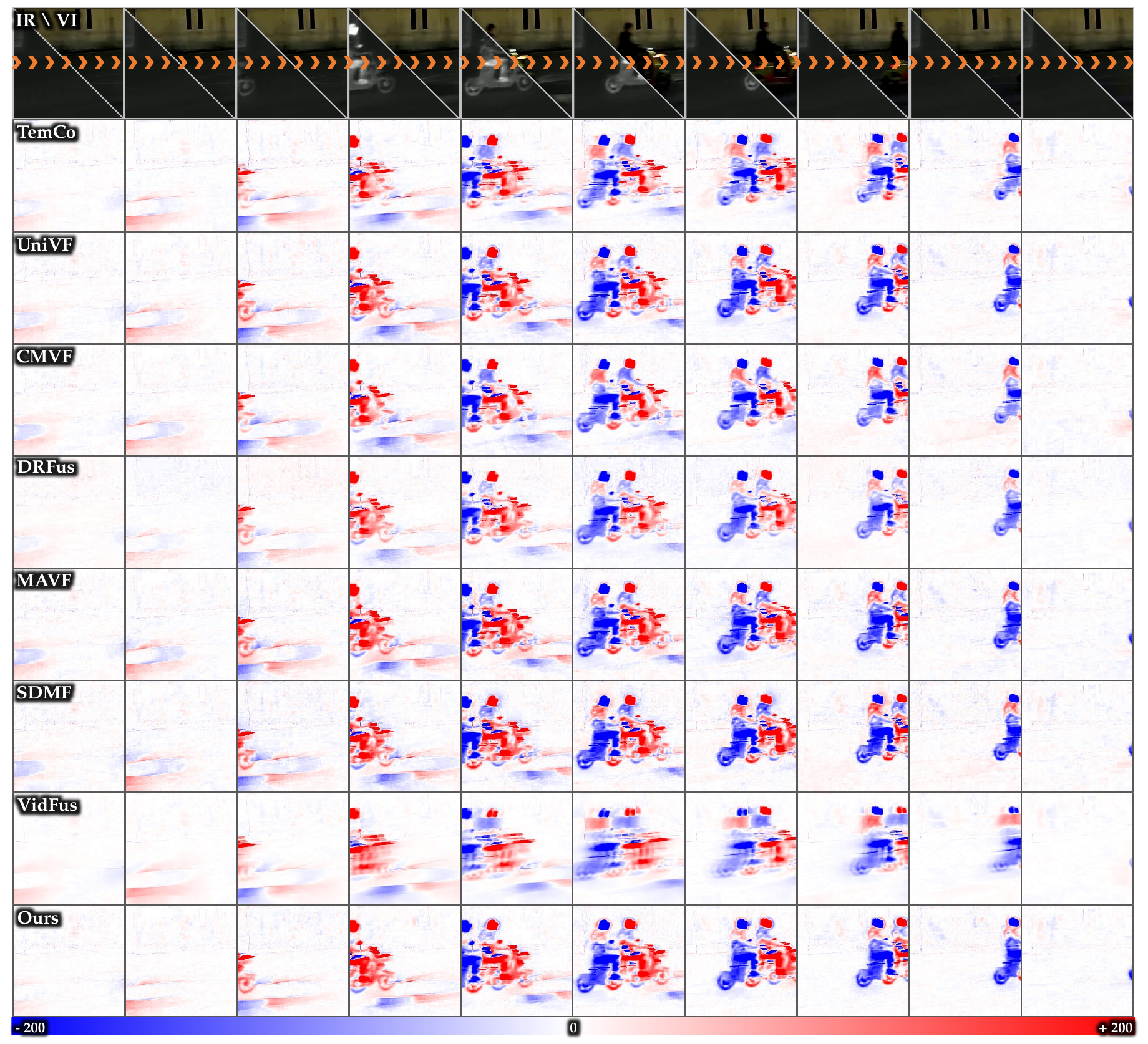} 
\caption{Presentation of frame-wise difference in the selected area. The moving target stands out most prominently in our results, and the background remains stable.}
\label{fig_tem2}
\end{figure}

\begin{table}[!t]
\centering
\footnotesize
\renewcommand{\arraystretch}{1.0}
\setlength{\tabcolsep}{1mm}
\caption{Quantitative comparison of temporal fusion stability with state-of-the-art approaches on four datasets. Bi and MS are abbreviations for metrics BiSWE and MS2R, respectively.}
\label{tab:table2}

\begin{tabular}{c|cc|cc|cc|cc}
    \toprule[0.8pt]
    \multirow{2}{*}{\textbf{Meth.}} 
    & \multicolumn{2}{c|}{\textbf{HDO}} 
    & \multicolumn{2}{c|}{\textbf{M3SVD}} 
    & \multicolumn{2}{c|}{\textbf{NOT-156}} 
    & \multicolumn{2}{c}{\textbf{VTMOT}} \\ 
    & Bi$_{\downarrow}$ & MS$_{\downarrow}$
    & Bi$_{\downarrow}$ & MS$_{\downarrow}$ 
    & Bi$_{\downarrow}$ & MS$_{\downarrow}$ 
    & Bi$_{\downarrow}$ & MS$_{\downarrow}$ \\
    \midrule
    TemCo  & 6.064 & 0.230 & 4.415 & 0.109 & 5.077 & 0.469 & \underline{4.554} & 0.363 \\
    UniVF  & 7.196 & 0.236 & 4.998 & 0.110 & 8.038 & 0.358 & 5.550 & \underline{0.325} \\
    CMVF  & 8.133 & 0.254 & \textbf{4.189} & 0.105 & 8.001 & 0.360 & 6.039 & 0.334 \\
    DRFus & 8.009 & 0.250 & 5.316 & 0.111 & 8.289 & 0.362 & 6.227 & 0.337 \\
    MAVF  & 8.320 & 0.246 & 4.574 & \underline{0.104} & 8.032 & 0.372 & 6.418 & 0.336 \\
    SDMF  & 7.257 & \textbf{0.221} & 4.570 & 0.106 & 8.666 & \underline{0.357} & 5.471 & 0.328 \\
    VidFus  & \underline{5.961} & 0.374 & 4.457 & 0.129 & \underline{4.499} & 0.834 & 4.942 & 0.537 \\
    
    \rowcolor{black!10} Ours  & \textbf{5.647} & \underline{0.227} & \underline{4.200} & \textbf{0.103} & \textbf{4.451} & \textbf{0.342} & \textbf{4.454} & \textbf{0.314} \\
    \bottomrule[0.8pt]
\end{tabular}
\end{table}

\subsection{Loss Functions}
To train the EvoMAN, we employ a composite objective $\mathcal{L}_{fus}$ that jointly constrains spatial distribution and temporal consistency. It can be formulated as:
\begin{equation}
\mathcal{L}_{fus} = \lambda_{spa}\mathcal{L}_{spa} + \lambda_{tem}\mathcal{L}_{tem},
\end{equation}
where $\lambda_{spa}$ and $\lambda_{tem}$ are balancing coefficients.

Given $\mathbf{I}_t$, $\mathbf{V}_t$, and $\mathbf{Y}_t$, we optimize the spatial fidelity of fused results by selecting the maximum response and define:
\begin{equation}
\mathcal{L}_{spa} = \parallel \mathbf{Y}_t - \delta(\mathbf{I}_t, \mathbf{V}_t) \parallel_1  + \parallel \nabla\mathbf{Y}_t - \delta(\nabla\mathbf{I}_t,\nabla\mathbf{V}_t) \parallel_1,
\end{equation}
where the two items encourage the model to preserve intensity and gradient information of inputs, respectively. $\delta$ denotes element-wise maximum calculation. $\nabla$ is Sobel gradient operator. The L$_1$-norm is employed to reduce over-smoothing.

For temporal consistency, we design a region-aware $\mathcal{L}_{tem}$ based on the learned evolution prior $\mathbf{P}$. Specifically, the $\mathbf{P}$ is converted into a dynamic region mask $\mathcal{R}_d$, while the complementary static region is $\mathcal{R}_s = 1 - \mathcal{R}_d$. The fused sequence is encouraged to preserve valid variations from source videos in $\mathcal{R}_d$, while we keep the $\mathcal{R}_s$ region stable:
\begin{equation}
\begin{aligned}
\mathcal{L}_{tem}={} & \left\| \mathcal{R}_{s}\odot (\mathbf{Y}_t - \bar{\mathbf{Y}}) \right\|_{1}\\
& + \left\| \mathcal{R}_{d}\odot \left(|\Delta\mathbf{Y}| - \delta\left( |\Delta\mathbf{I}|,|\Delta\mathbf{V}| \right) \right) \right\|_{1},
\end{aligned}
\end{equation}

where $\bar{\mathbf{Y}}$ denotes the mean of the multiple frames within local windows, $\Delta(\cdot)$ represents frame-wise changes.

In addition, during the warm-up stage, we introduce a pseudo-event supervision $\mathcal{L}_e= \parallel \mathcal{E} - \zeta^{\mathrm{vi}} \parallel_1$ to ensure that proposed network is able to capture visible variations, where $\mathcal{E}$ denotes the simulated events and $\zeta^{\mathrm{vi}}$ is the extracted visible temporal cue \cite{kim2024faeb}.

\begin{figure}[h]
\centering
\includegraphics[width=\linewidth]{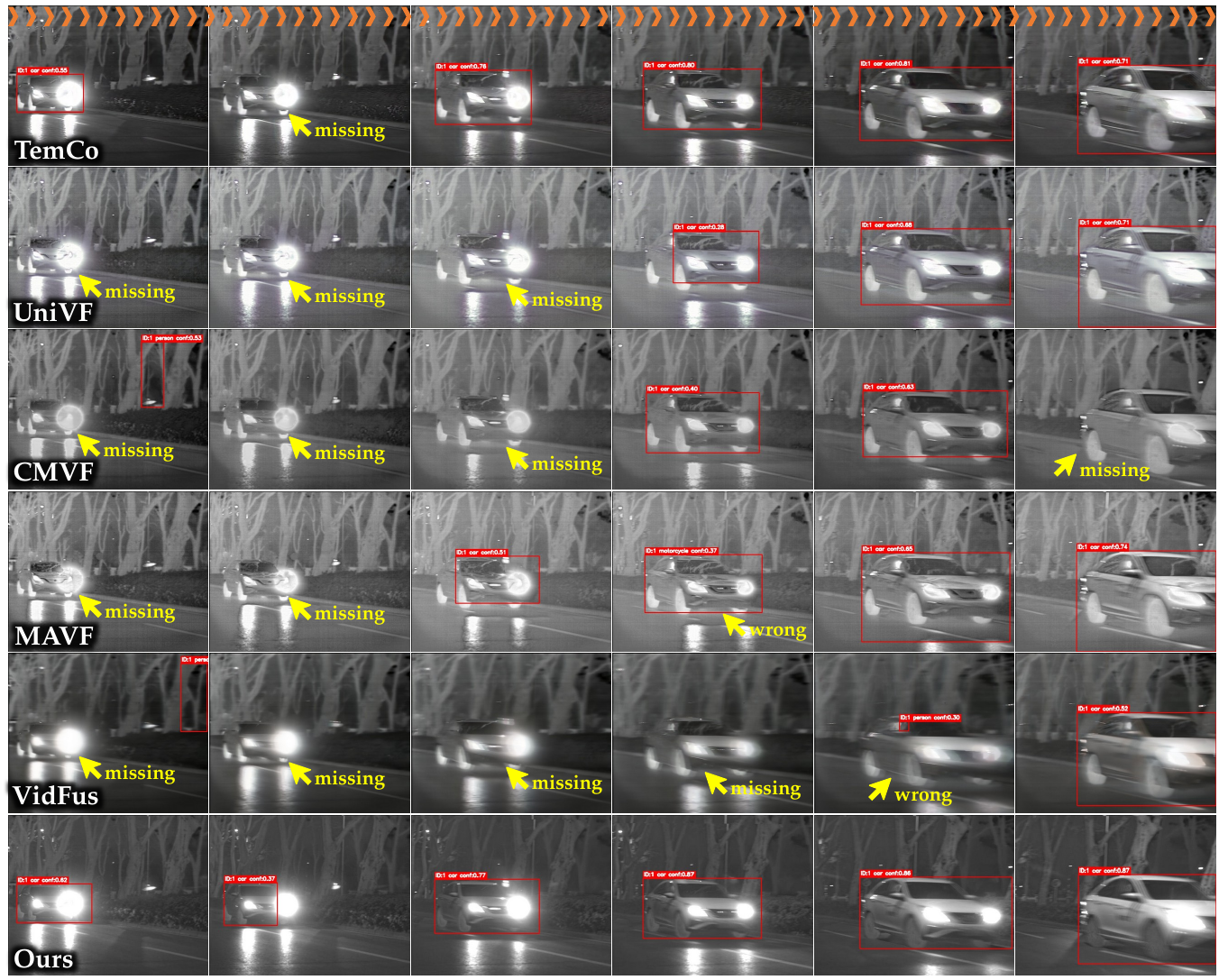} 
\caption{Qualitative comparison of the downstream tracking task on the NOT-156 dataset. The remaining DRFusion and SDMFusion methods all failed to detect the target.}
\label{fig_tra}
\end{figure}

\begin{table}[!t]
\centering
\footnotesize
\renewcommand{\arraystretch}{1.0}
\setlength{\tabcolsep}{2.8mm}
\caption{Quantitative comparison of the downstream tracking task on the NOT-156 dataset.}
\label{tab:table3}

\begin{tabular}{c|cccc}
    \toprule[0.8pt]
    \multirow{2}{*}{\textbf{Method}} 
    & \multicolumn{4}{c}{\textbf{NOT-156}} \\ 
    & AUC$_{\uparrow}$ & SR@0.5$_{\uparrow}$ & SR@0.75$_{\uparrow}$ & DP@20$_{\uparrow}$ \\
    \midrule
    TemCo  & 0.263 & 0.281 & 0.230 & 0.272 \\ 
    UniVF  & 0.234 & 0.246 & 0.198 & 0.232 \\
    CMVF  & 0.252 & 0.267 & 0.217 & 0.254 \\
    DRFus & \underline{0.277} & 0.286 & 0.236 & 0.275 \\
    MAVF  & 0.238 & 0.251 & 0.201 & 0.239 \\
    SDMF  & 0.269 & \underline{0.298} & \underline{0.244} &\textbf{0.282} \\
    VidFus  & 0.246 & 0.262 & 0.214 & 0.250 \\
    
    \rowcolor{black!10} Ours  & \textbf{0.291} & \textbf{0.304} & \textbf{0.257} & \underline{0.278} \\
    \bottomrule[0.8pt]
\end{tabular}
\end{table}

\section{Experiments}
\subsection{Comparison Configuration}
Our experiments are conducted on four public datasets of infrared and visible video fusion: HDO \cite{xie2024rcvs}, M3SVD \cite{Tang2026VideoFusion}, NOT-156 \cite{sun2025not156}, and VTMOT \cite{zhu2025vtmot}. Seven state-of-the-art fusion methods are selected to validate the performance of the proposed EvoMAN, including TemCoCo \cite{gong2025temcoco}, UniVF \cite{zhao2025univf}, CMVF \cite{ding2026cmvf}, DRFusion \cite{li2026drfusion}, MAVFusion \cite{li2026mavfusion}, VideoFusion \cite{Tang2026VideoFusion}, and SDMFusion \cite{liu2026sdmfusion}. In addition, we employ two categories of metrics for quantitative comparison, incorporating Normalized Mutual Information (NMI), Visual Information Fidelity (VIF), and Structural Similarity (SSIM) for spatial assessment \cite{li2026scsfusion, liu2025ivifzoo}, alongside Bi-directional Self-Warping Error (BiSWE) and Motion Smoothness with Dual Reference Videos (MS2R) for temporal assessment. The capacity of memory bank is set to 100. More implementation details are provided in the supplementary material.

\subsection{Fusion Comparison}
To verify spatial fusion quality, Fig. 4 presents representative frames from four datasets. The proposed EvoMAN excels in object preservation and detail restoration across diverse scenes. Specifically, in the HDO group, TemCoCo and MAVFusion exhibit blurred car boundaries. DRFusion produces overly dark results, which are not suitable for visual observation. The remaining methods lose the information about the rear of the car. As shown in the M3SVD group, most methods rely too heavily on infrared features, obscuring details of objects. The brightness of DRFusion is still too low. Although MAVFusion performs well on persons, it produces black artifacts between the buildings in the distance. Similarly, only TemCoCo, VideoFusion, and ours can alleviate the interference caused by infrared noise in the NOT-156 comparison. However, those two methods lack sufficient clarity at the boundaries of the body. For the final VTMOT case, all competing methods generate over-smoothed outputs with low contrast except ours. The quantitative results in Table 1 further support our superiority. EvoMAN ranks first or second across the majority of metrics. These results indicate that our method can yield visually appealing fused images with thermal information and texture details.

\begin{figure}[h]
\centering
\includegraphics[width=\linewidth]{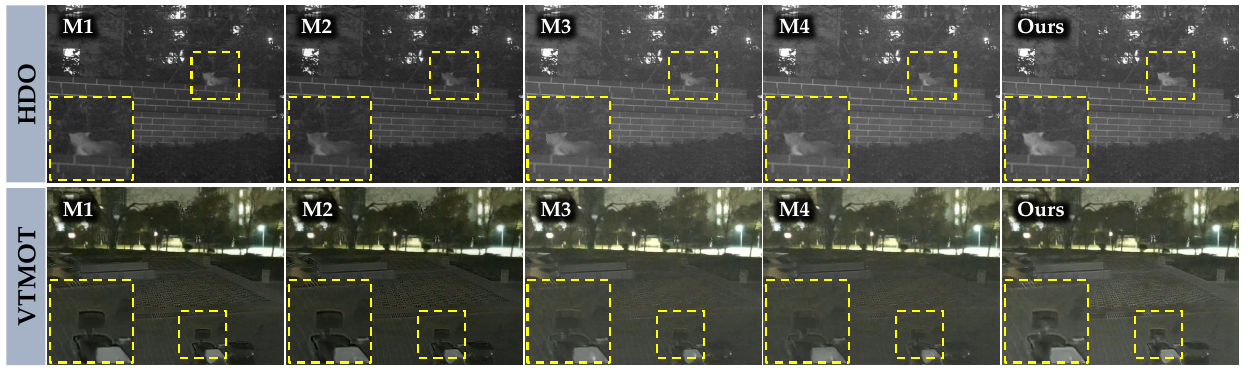} 
\caption{Qualitative ablation comparison about spatial fusion quality on the HDO and VTMOT datasets.}
\label{fig_abl1}
\end{figure}

\begin{figure}[h]
\centering
\includegraphics[width=\linewidth]{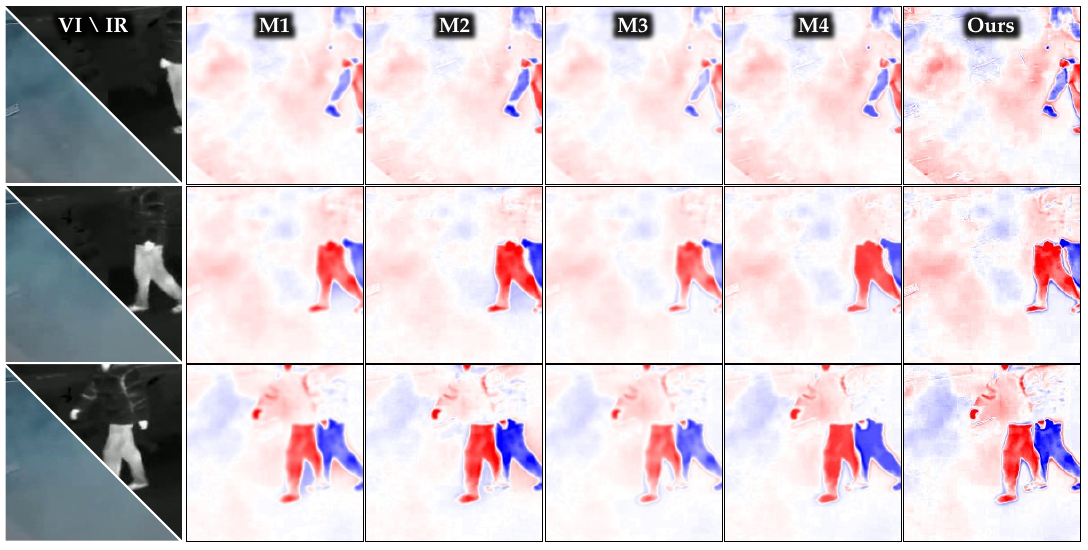} 
\caption{Qualitative ablation comparison about temporal fusion stability on the M3SVD dataset.}
\label{fig_abl2}
\end{figure}

\subsection{Temporal Comparison}
To evaluate temporal stability across multiple fused frames, we perform the temporal comparison analysis on the M3SVD dataset. As illustrated in Fig. 5, we set a reference line at a certain position of the source images. Subsequently, the pixels on this line are stacked together along the temporal dimension to form a time slice map. Ideally, temporally consistent results should produce continuous trajectories. Despite the fact that SDMFusion is comparable to ours, it still exhibits blurred boundaries on the left side of the highlighted region. Furthermore, we also compute the pixel difference between consecutive frames. Fig. 6 shows the visualization, where positive and negative differences are marked in red and blue with color saturation indicating the magnitude of the absolute difference. Compared with TemCoCo, CMVF, DRFus, and VideoFusion, our method produces more prominent dynamic objects, indicating superior capability to perceive and preserve significant temporal information. Notably, EvoMAN produces the most stable background, which remains close to white, especially in the first frame. Table 2 reports the quantitative temporal experiment, where our method outperforms others across most metrics. It is obvious that the proposed method not only achieves the best metric scores but also maintains consistently stable trends over time, indicating outstanding temporal consistency.

\begin{figure}[h]
\centering
\includegraphics[width=\linewidth]{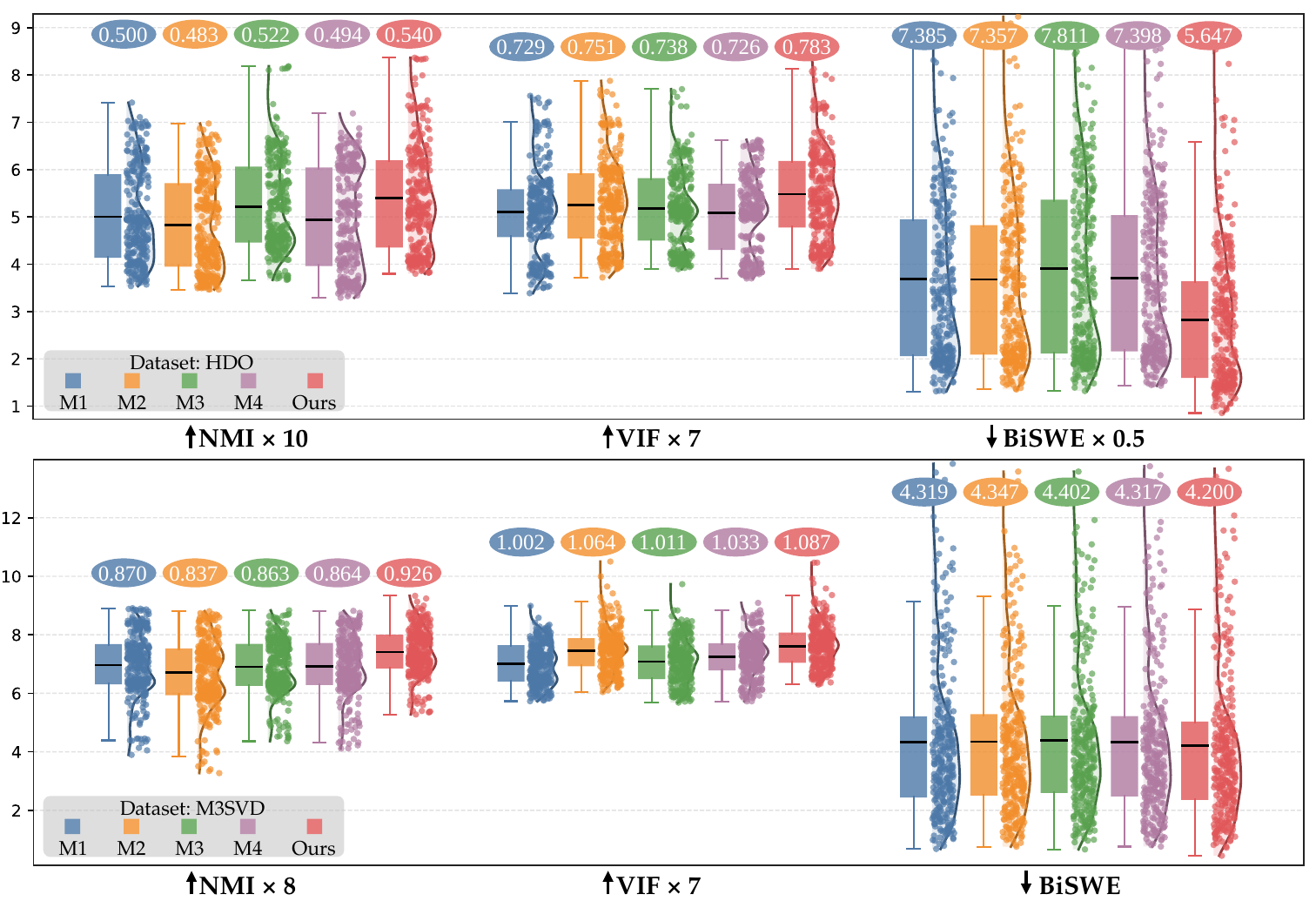} 
\caption{Visual analysis of NMI, VIF, and BiSWE for different ablation variants on the HDO and M3SVD datasets. The full model achieves the best overall performance.}
\label{fig_visual}
\end{figure}

\subsection{Tracking Comparison}
To demonstrate the downstream utility of fused videos, we conduct object tracking experiments on the NOT-156 dataset by directly applying ByteTrack \cite{zhang2022bytetrack} with a pre-trained YOLOv11n \cite{khanam2024yolov11} detector without fine-tuning on fused images. We report AUC, SR@0.5, SR@0.75, and DP@20, where AUC reflects the overall tracking success, SR measures the proportion of frames whose bounding-box overlap exceeds the given threshold, and DP@20 evaluates whether the predicted target center is within 20 pixels of the ground truth. As shown in Fig. 7, existing methods often suffer from missed detections or wrong associations under motion blur and low-contrast backgrounds, while our method maintains more continuous and reliable target responses across the sequence. Quantitatively, Table 3 shows that our method achieves the best AUC, SR@0.5, and SR@0.75, indicating that the proposed fusion strategy provides more robust target representation and more stable temporal cues for downstream tracking.

\subsection{Ablation Comparison}
To demonstrate the effectiveness of each key component in EvoMAN, we conducted systematic ablation studies on four datasets. Specifically, we removed the temporal extraction design for infrared and visible sequences and replaced them with standard convolution and normalization layers. These two sets of experiments correspond to the M1 and M2 ablation variants, respectively. In M3, we removed the memory bank and related operations, limiting temporal modeling to short windows. M4 represents the model trained without $\mathcal{L}_{tem}$. As presented in Fig. 8 and Fig. 9, performance is affected whenever any single component is removed in terms of spatial quality and temporal stability. For the quantitative experiments, we also present the numerical distributions of key metrics on the HDO and M3SVD datasets in Fig. 10. It is clear that the full model performs the best, demonstrating the effectiveness of each component in the network.

\section{Conclusion}
In this paper, we present a novel evolution-driven memory-augmented network, called EvoMAN. By extracting modality-specific temporal characteristics tailored to distinct sensor properties, our framework synthesizes a joint evolution prior that explicitly guides the spatial-temporal aggregation. Rather than only relying on adjacent frame-by-frame propagation, EvoMAN incorporates a capacity-fixed memory bank to store and retrieve informative key-value embeddings across the timeline. This design allows the framework to query non-adjacent historical context, reinforcing continuity of dynamic targets while suppressing transient motion artifacts and background flickering. Extensive evaluations across multiple benchmarks demonstrate that EvoMAN achieves superior spatial quality and outstanding temporal coherence, thereby benefiting advanced visual perception in real-world applications.

\section*{Acknowledgments}
This work was supported by the Beijing Natural Science Foundation (Grant No. L257003), and by the National Natural Science Foundation of China (Grant No. 62376024).

\bibliography{aaai2027}

% Check whether the conference requires a reproducibility checklist to be included in the paper.
% If so, you can uncomment the following line and ajust the path to include it.
% \input{ReproducibilityChecklist.tex}

\end{document}